\documentclass[11pt]{article}
\PassOptionsToPackage{table}{xcolor}
\usepackage{arxiv}
\definecolor{ourrow}{HTML}{EFF6FF}
\definecolor{accentblue}{HTML}{1D4ED8}
\usepackage{amsmath,amssymb,mathtools,amsthm}
\usepackage{booktabs,graphicx,multirow,subcaption}

\usepackage{placeins}
\usepackage{algorithm,algorithmic}
\usepackage[numbers,sort&compress]{natbib}

\renewcommand{\cite}[1]{\citep{#1}}
\newcommand{\BibStyle}{unsrtnat}

\shorttitle{StreamRUA: Full-Duplex Streaming Robot-Use Agents (Working Paper)}
\title{StreamRUA: Full-Duplex Streaming Robot-Use Agents}
\author{
  \textbf{Lin Yao}\\[4pt]
  {\small\itshape Working Paper --- This manuscript and codebase are under active development and frequently updated.}\\
  {\small \url{https://github.com/synsis/StreamRUA}}
}

\begin{document}

\maketitle

\begin{abstract}
Robot-Use Agents (RUAs) allow general-purpose Vision-Language Models (VLMs) to control robots directly, yet existing designs struggle to balance efficiency and responsiveness: querying the model after every action incurs high latency, whereas multi-step plans struggle to handle scene changes during execution. Streaming actions as they are generated overlaps inference with motion, but text generation is still much faster than robotic execution, leaving later queued actions grounded in outdated observations. Executing buffered actions blindly causes errors, while flushing the queue on every scene update loses the efficiency of multi-step planning. We present \textbf{StreamRUA}, a training-free, full-duplex streaming runtime over standard robot controllers that requires no privileged simulator state, extra verifier models, or policy retraining. StreamRUA streams self-contained single-line action primitives and begins execution upon newline arrival to overlap generation with motion. Right before each queued command executes, lightweight local rules validate it against live state: small 3D drifts are corrected in place, proprioceptive faults, large shifts, or human overrides immediately abort the active stream and clear stale commands, and gripper releases are checked against support clearance to prevent mid-air drops. Structured execution receipts and adaptive thinking further support rapid closed-loop replanning. Across 187 zero-shot tasks in three simulators, StreamRUA achieves higher or comparable accuracy at substantially lower wall-clock time than external RUA baselines, while under real-time 20\,Hz dynamic perturbations it eliminates drift-induced queue flushes and cuts live human-override latency by over an order of magnitude.
\end{abstract}

\section{Introduction}
\label{sec:intro}

General-purpose robots must reason about unfamiliar tasks while remaining responsive to a continuously changing physical world. A single manipulation episode can require disambiguating visually similar objects, coordinating multi-stage sub-goals, and recovering from unexpected physical disturbances or live human redirection. These requirements pull the decision-making stack in opposite directions: open-ended multimodal reasoning benefits from substantial computation, whereas physical interaction demands timely decisions grounded in the current state of the environment. How can a robot harness the reasoning capabilities of general-purpose foundation models while maintaining responsive, closed-loop physical execution?

\begin{figure}[t]
    \centering
    \includegraphics[width=\textwidth]{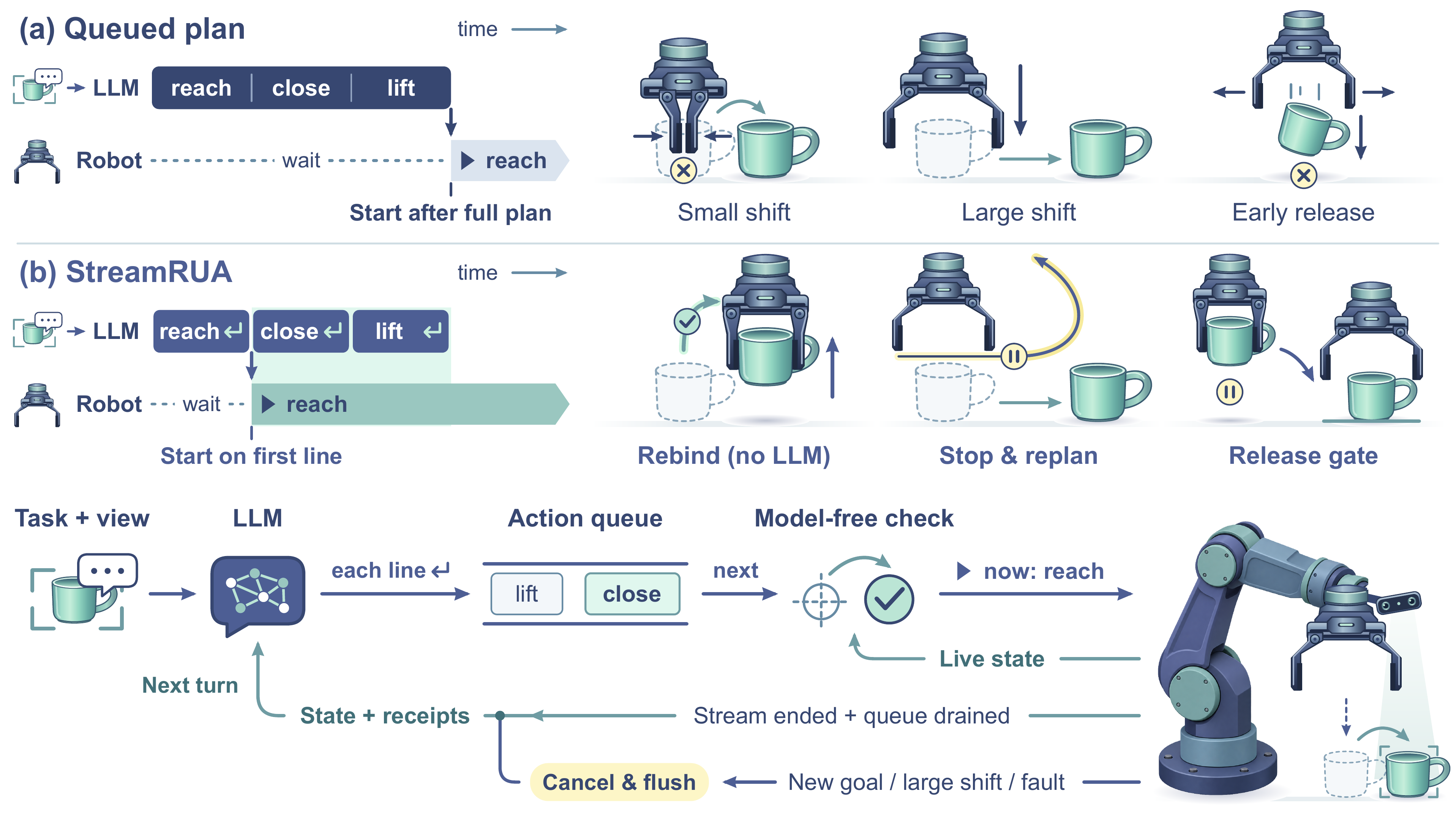}
    \caption{\textbf{StreamRUA overlaps planning and execution.} \textbf{(a)} The queued baseline waits for the full LLM response. \textbf{(b)} StreamRUA queues actions line by line and starts \texttt{reach} while the LLM generates \texttt{close} and \texttt{lift}. Local rules correct small shifts without another LLM call and block unsafe releases. Large shifts trigger replanning (yellow arrow). Dashed cups mark prior positions.}
    \label{fig:overview}
\end{figure}

Vision-Language-Action (VLA) policies~\cite{kim2024openvla,black2024pi0,pi05_2025,nvidia2025gr00t} address this challenge by mapping observations and language directly to low-level motor actions or short action chunks. Recent advances in action chunking and asynchronous inference~\cite{rtc2025,react2026} improve control continuity and responsiveness, yet strict control-frequency inference budgets make heavy open-ended reasoning difficult to invoke at every decision, and generalization under spatial swaps and novel task phrasings remains challenging for many evaluated policies~\cite{liberopro2025}. Robot-Use Agents (RUAs)~\cite{liang2023cap,capx2026,li2026k1,yuan2026unirobot,fastrua2026} pursue a complementary paradigm that casts robotic manipulation as a form of general-purpose tool use for Vision-Language Models (VLMs): from zero-shot visual tool calling and multi-step code synthesis~\cite{liang2023cap,capx2026} to strong generalization on challenging benchmarks such as \textsc{LIBERO-PRO}~\cite{liberopro2025} and \textsc{RoboDojo}~\cite{yuan2026unirobot}, frontier VLMs increasingly demonstrate the potential to control robots directly through structured perception and control interfaces. Existing RUA designs largely divide into two regimes: \emph{high-frequency, short-horizon} agents (such as K1~\cite{li2026k1}, CaPtain~\cite{captain2026}, and Fast-RUA~\cite{fastrua2026}) refresh decisions after each action to keep observations fresh, but require dozens of model calls per episode, making unmodified frontier-VLM inference slow; conversely, \emph{low-frequency, multi-step} programs and action queues~\cite{liang2023cap,capx2026,chunkact2026} (and asynchronous scheduling~\cite{yuan2026unirobot}) amortize planner latency across multiple actions with far fewer calls, yet struggle to handle scene changes during execution.

Bridging these two regimes requires combining the low call count of multi-step planning with the responsiveness of short-horizon control. A natural approach is streaming execution—dispatching actions incrementally as the model generates them rather than waiting for the full response to finish, as in streaming Computer-Use Agents (CUAs) such as Freefall~\cite{freefall2026}. Streaming alone, however, only hides generation wait before the first action; it does not solve the fact that text generation is much faster than physical motion. While modern VLMs can emit a multi-step plan in a fraction of a second, executing even a single robotic motion typically takes several seconds (\S\ref{sec:exp_dynamic}), leaving later buffered actions grounded in observations that are already seconds old. During this window, objects may drift or shift, grasps may slip, or humans may redirect the task; moreover, physical manipulation includes irreversible actions—such as releasing a held object above an unsupported height—that cannot be undone once executed on a stale or incomplete plan. Executing queued actions blindly acts on outdated geometry, whereas discarding the entire queue on every scene update collapses multi-step amortization back into costly frequent replanning. The core runtime challenge is therefore to determine, right before each buffered action executes, which actions remain valid, which can be silently updated in place, and which must trigger replanning.

We introduce \textbf{StreamRUA} (Figure~\ref{fig:overview}), a full-duplex line-streaming RUA runtime over standard low-level robot controllers that combines the low call count of multi-step planning with the responsiveness of short-horizon control—without privileged simulator state, extra neural verifiers, or policy retraining. Rather than proposing a new learning algorithm, StreamRUA is a systems and engineering integration: individual building blocks—such as action primitives, streaming dispatch, runtime monitoring, and optional perception or VLA skill plugins—build on prior RUA and streaming-agent literature, and our focus is assembling them into one unified, model-free closed-loop runtime across unmodified VLMs and standard controllers:
\begin{enumerate}
    \item \textbf{Line-Oriented Action Primitives \& Full-Duplex Streaming Execution (\S\ref{sec:dual_lane}).} Robot actions are formulated as self-contained single-line primitives (replacing multi-line scripts or JSON queues that must finish before parsing), allowing an incremental parser to dispatch Line~1 upon newline arrival rather than waiting for the full response and overlapping token generation with physical motion.
    \item \textbf{Rule-Based Commit-Time Validation \& Dynamic Pose Re-Binding (\S\ref{sec:contracts}).} Right before each queued command executes, a pure rule-based local program compares its planned target against live 3D object tracks and proprioception: small target drifts are absorbed in place by recomputing the target pose (with 20\,Hz approach tracking and grasp-offset propagation from pick to place) without re-querying the VLM.
    \item \textbf{Proprioceptive Self-Feedback, Mid-Stream Preemption \& Release Gating (\S\ref{sec:contracts}).} During motion, encoder and gripper self-feedback immediately catches physical faults—including commanding a move while stalling in place, closing on empty air, and mid-transit slip—alongside large object shifts or live human overrides; on any trigger, a background watchdog closes the in-flight model stream, preempts active motion, and flushes stale queued lines, while a rule-based safety gate checks end-effector clearance above the support surface before opening the gripper to prevent irreversible mid-air drops.
    \item \textbf{Receipt-Driven Replanning, Adaptive Thinking \& Episodic History (\S\ref{sec:clocks}).} Structured execution receipts, safety denials, and fault codes are fed back to the VLM (while guarding against repeated no-progress loops), paired with an adaptive thinking scheduler (enabling stronger reasoning on Turn~1 and recovery or stage-transition turns while dropping to a lighter tier or disabling it on smooth continuations) and optional intra-episode key--value (KV) turn history for multi-stage tasks.
\end{enumerate}

We evaluate StreamRUA across 187 canonical manipulation tasks spanning three simulators (\textsc{LIBERO-PRO}~\cite{liberopro2025}, standard \textsc{LIBERO}~\cite{liu2023libero}, \textsc{RoboSuite} 1.5~\cite{zhu2020robosuite}, and pure-RGB dual-arm \textsc{RoboDojo}), followed by controlled real-time 20\,Hz dynamic disturbance tests (continuous object drift, large shifts, and live human overrides), component ablations, and per-stage latency breakdowns (\S\ref{sec:exp}). Across all three simulators, StreamRUA sustains multi-step speed and closed-loop recovery, while under real-time 20\,Hz continuous drift at matched reasoning it eliminates all queue flushes ($22 \to 0$) and halves mean planner turns ($6.6 \to 3.3$) at unchanged success.

\section{Related Work}
\label{sec:related}

\paragraph{Vision-Language-Action (VLA) Policies.}
End-to-end VLA models~\cite{kim2024openvla,black2024pi0,pi05_2025,nvidia2025gr00t} map visual observations and language directly to low-level motor actions or continuous action chunks. To reduce inference lag at control frequency, asynchronous chunking methods such as RTC~\cite{rtc2025} and React~\cite{react2026} overlap next-chunk inference with continuous execution, while dual-rate System-1/System-2 policies such as Fast-in-Slow~\cite{fastinslow2025}, OneTwoVLA~\cite{onetwovla2026}, InSync~\cite{insync2026}, and PICA~\cite{pica2026} jointly train fast motor actors with slower semantic reasoning backbones. While VLA policies excel at smooth, contact-rich motor control, they require dedicated robotic training data and can degrade under spatial swaps or novel task phrasings~\cite{liberopro2025}. StreamRUA pursues a complementary zero-shot runtime over general VLMs, while allowing frozen VLAs such as $\pi_{0.5}$~\cite{pi05_2025} to be attached as optional, chunk-interruptible skill plugins for articulated sub-tasks.

\paragraph{Robot-Use Agents and Asynchronous Execution.}
Building on Code-as-Policies~\cite{liang2023cap}, modern RUA harnesses follow three main directions: general interactive tool-calling frameworks (such as Robo-Harness K1~\cite{li2026k1}, RoboHarness~\cite{roboharness2026}, CaAP~\cite{caap2026}, and large-scale harness design studies~\cite{xharness2026}) that keep feedback fresh via step-by-step calls at high round-trip cost; \emph{post-trained and RL-accelerated RUAs} (such as Fast-RUA~\cite{fastrua2026}, CaPtain~\cite{captain2026}, RoboHarness-RL~\cite{roboharnessrl2026}, and Phycoder~\cite{phycoder2026}) that fine-tune or RL-optimize smaller open models to make frequent tool calls faster and more reliable; and \emph{multi-step amortization and asynchronous agentic planners}—including multi-step programs and action queues (CaP-X~\cite{capx2026}, uni-robot-agent~\cite{yuan2026unirobot}, ChunkAct~\cite{chunkact2026}) as well as speculative or asynchronous schedulers (RA-RT~\cite{rart2026}, FlashRobo~\cite{flashrobo2026}, ReSOAR~\cite{resoar2026}, ARC~\cite{arc2026}) that overlap coarse planning with execution or flush pending queues on perturbation. Orthogonal to model post-training and student distillation, StreamRUA acts as a training-free, rule-based execution layer over unmodified frontier VLMs: streaming self-contained single-line primitives over Server-Sent Events (SSE), recomputing target poses locally on small 3D drifts without re-querying the planner, closing active streams immediately on major shifts or live human overrides, and gating irreversible gripper releases before actuator handoff.

\paragraph{Streaming Agents and Physical Safety.}
Streaming CUAs such as Freefall~\cite{freefall2026} pioneered newline-dispatched desktop commands, versioned element tables, decoupled fast deciders, and overlapped risk gating. In physical robotics, runtime monitors such as Code-as-Monitor~\cite{cam2025}, FIPER~\cite{fiper2025}, AgentChord~\cite{agentchord2026}, ProAct-VLM~\cite{proactvlm2026}, and EgoOddball~\cite{egooddball2026} detect or predict failures after actions are underway or via external verifiers. StreamRUA adapts streaming CUA principles to 3D physical dynamics by replacing pixel-area suppression with inline proprioceptive checks and versioned 3D tracking, and by gating irreversible gripper releases (\texttt{open}) against live end-effector support clearance before actuator handoff.

\section{Method}
\label{sec:method}

StreamRUA is a training-free, full-duplex runtime over standard robot controllers that requires no privileged simulator state, extra verifier models, or policy retraining (Algorithm~\ref{alg:streamrua}). It consists of four lightweight pieces: single-line streaming commands (\S\ref{sec:dual_lane}), rule-based pre-execution checks and safety guards (\S\ref{sec:contracts}), receipt-driven replanning with adaptive thinking and optional intra-episode history (\S\ref{sec:clocks}), and optional non-privileged plugins for cross-simulator portability (\S\ref{sec:grounding}). Default parameter values and low-level control details appear in Appendix~\ref{app:impl} (Table~\ref{tab:hyperparams}).

\subsection{Single-Line Primitives and Streaming Execution}
\label{sec:dual_lane}

\paragraph{Single-Line Action Primitives.}
Instead of emitting full Python scripts or JSON blocks that must finish before parsing, the VLM streams one self-contained command per line over Server-Sent Events (SSE):
\begin{quote}
\footnotesize\ttfamily
\textbf{Geometric:} reach o<id>:<ver> <pregrasp|grasp|preplace|support|handle> [slow|normal]\\
\phantom{\textbf{Geometric:} }close [o<id>:<ver>] [gentle|firm] \;|\; open [o<id>:<ver>]\\
\phantom{\textbf{Geometric:} }move <x> <y> <z> [slow|normal] \;|\; delta <dx> <dy> <dz> [slow|normal]\\
\phantom{\textbf{Geometric:} }lift <dz> [slow|normal] \;|\; yaw <deg> [slow|normal]\\
\textbf{Optional VLA Skill:} skill [o<id>:<ver>] "<sub-goal>" [steps]\\
\textbf{Read-Only:} query "<noun>" \;|\; inspect o<id>:<ver> \;|\; observe \;|\; done "<msg>"
\end{quote}
Each valid line is placed into queue $Q$ the moment its newline arrives (up to $K$ lines per turn). Commands reference tracked objects symbolically (\texttt{o<id>:<ver>}, resolved to live 3D coordinates right before motion) or use direct coordinates/offsets (\texttt{move}/\texttt{delta}/\texttt{lift}/\texttt{yaw}) when no vision plugin is attached; read-only verbs scan missing objects (\texttt{query}/\texttt{inspect}), refresh the view (\texttt{observe}), or end the task (\texttt{done}).

\paragraph{Overlapped Execution, Two Lanes, and Live Local State.}
Unlike a conventional \emph{blocking} agent that waits for the entire VLM reply before moving, StreamRUA starts executing Line~1 as soon as it arrives while later lines continue streaming in the background (under real-time execution at control rate $f_{\text{ctrl}}=20$\,Hz, the arm holds position while idle so physics keeps advancing). Each command maps directly by verb name to a built-in local controller along two lanes: \textbf{Lane~A (Geometric Control)} drives standard low-level motion interfaces (such as Cartesian \texttt{OSC\_POSE} or joint-space IK) and gripper actuation at $f_{\text{ctrl}}$, while \textbf{Lane~B (Optional VLA Skill)} delegates articulated sub-tasks (e.g., opening a drawer) to a frozen VLA ($\pi_{0.5}$~\cite{pi05_2025}) in interruptible $H_{\text{vla}}$-step chunks. Enabling both lanes is \emph{dual-lane}; disabling Lane~B is \emph{Lane~A only}. Throughout the episode, the runtime tracks three non-privileged local states: robot \emph{proprioception} (end-effector pose, gripper width, and whether an object is held), \emph{primary/wrist RGB images} (with optional Set-of-Mark (SoM) ID badges), and an optional \emph{3D Scene Table} $\mathcal{S}$ built by vision plugins (storing each object's ID/version \texttt{o<id>:<ver>}, 3D center $\mathbf{c}$, and height; $\mathcal{S}_{\text{plan}}$ is the snapshot sent to the VLM and $\mathcal{S}_{\text{live}}$ is the continuously updated table).

\subsection{Rule-Based Pre-Execution Checks and Safety Guards}
\label{sec:contracts}

Because VLM generation is much faster than physical arm motion, queued commands often wait several seconds before their turn to execute. Right before handing any queued command to the robot, StreamRUA runs three deterministic, model-free local rules (summarized in Table~\ref{tab:contracts}):

\begin{table}[t]
\centering
\caption{\textbf{Rule-based local handling before and during execution.} All checks run locally without extra neural models (default thresholds in Appendix Table~\ref{tab:hyperparams}).}
\label{tab:contracts}
\resizebox{\linewidth}{!}{%
\begin{tabular}{llc}
\toprule
Runtime Condition & Local Rule-Based Action & Re-Query VLM? \\
\midrule
Small 3D object drift ($d \le \delta_{\text{rebind}}$) & Recompute target pose from $\mathcal{S}_{\text{live}}$ (and propagate grasp offset) & \textbf{No} \\
Hardware fault (stall / empty grasp / slip), large shift, or human override & Close active HTTP stream, stop current motion, clear queued commands & \textbf{Yes} (immediate) \\
Unsupported mid-air release (height $>h_{\max}$ or offset $>r_{\max}$) & Block \texttt{open}, keep holding object, clear queue, request descent & \textbf{Yes} (corrective) \\
\bottomrule
\end{tabular}}
\end{table}

\begin{enumerate}
    \item \textbf{Small Drift $\to$ Update Pose in Place.} Before running an object-referenced command, StreamRUA checks object visibility, matching version, freshness ($\le t_{\max}$), and 3D drift $d = \|\mathbf{c}_{\text{live}} - \mathbf{c}_{\text{plan}}\|_2 \le \delta_{\text{rebind}}$ (with tighter tolerance for grasping than placing or approaching). Within tolerance, it recomputes the 3D target directly from $\mathcal{S}_{\text{live}}$ without calling the VLM again, and automatically carries over the horizontal grasp offset from pick to place.
    \item \textbf{Physical Fault, Large Shift, or Human Override $\to$ Abort and Replan.} During motion, encoder and gripper feedback immediately catches three hardware failures: \emph{motion stall} (no progress while far from goal), \emph{empty grasp} (closed jaws too narrow), and \emph{mid-air slip} (held width drops). A background monitor watches these faults alongside large object shifts (jumps $>\delta_{\text{ver}}$ or drift exceeding $\delta_{\text{rebind}}$) and \emph{live human instruction overrides}. Any trigger immediately closes the active model stream, stops the current motion, flushes stale commands in $Q$, and starts a new planning turn.
    \item \textbf{Release Safety Gate (\texttt{SafetyGate}).} Every command is screened against workspace bounds $\mathcal{W}$. Right before executing \texttt{open} while holding an object, \texttt{SafetyGate} verifies end-effector height $e_z$ above the target support top $z_{\text{top},s}$ ($e_z - z_{\text{top},s} \le h_{\max}$) and horizontal offset ($\le r_{\max}$); if too high or misaligned, it blocks \texttt{open}, keeps holding the object, clears remaining queued lines, and prompts the VLM to descend first.
\end{enumerate}

\begin{algorithm}[t]
\caption{StreamRUA Full-Duplex Turn Loop (Turn $k$)}
\label{alg:streamrua}
\begin{algorithmic}[1]
\REQUIRE Task $\tau$, latest RGB frames, planning snapshot $\mathcal{S}_{\text{plan}}$, live state $(\mathcal{S}_{\text{live}}, \mathbf{q}_{\text{live}})$
\STATE Initialize cancel flag $\chi \leftarrow 0$, empty queue $Q \leftarrow \varnothing$; start background monitor (faults, large shifts, human override)
\STATE \textbf{Producer (concurrent with Consumer):} stream tokens from VLM given $(\tau, I_{\text{SoM}}, I_{\text{wrist}}, \mathcal{S}_{\text{plan}}, \mathbf{q}_{\text{live}}, \text{thinking}(k))$
\FOR{each complete line $c$ parsed on newline (up to $K$ lines)}
    \IF{$\chi = 1$} \STATE close HTTP stream and \textbf{break} \hfill $\triangleright$ aborted mid-stream \ENDIF
    \STATE Run fast bounds check on $c$ and enqueue $c$ into $Q$; stop early if $c$ is \texttt{done}
\ENDFOR
\STATE \textbf{Consumer (concurrent with Producer):}
\WHILE{pop next command $c$ from $Q$ while $\chi = 0$}
    \IF{$c$ is read-only}
        \STATE Execute \texttt{query}/\texttt{inspect}/\texttt{observe}/\texttt{done}; yield turn when done
    \ELSE
        \STATE Run pre-execution checks and \texttt{SafetyGate} on $c$ against $(\mathcal{S}_{\text{live}}, \mathbf{q}_{\text{live}})$
        \IF{check fails or \texttt{open} denied}
            \STATE Set $\chi \leftarrow 1$; clear $Q$; record corrective feedback; \textbf{break}
        \ELSE
            \STATE Update target pose in place (if small drift) and execute on Lane~A or Lane~B; log receipt \& latency
        \ENDIF
    \ENDIF
\ENDWHILE
\STATE Stop background monitor and close HTTP stream if still open.
\end{algorithmic}
\end{algorithm}

\subsection{Receipt-Driven Replanning, Adaptive Thinking, and KV History}
\label{sec:clocks}

Every finished, updated, aborted, or safety-blocked action writes a brief structured receipt (outcome, fault, or denial reason) into the next turn's prompt, while a local guard skips repeated no-progress loops. To balance accuracy and speed, \emph{Adaptive Thinking} turns on stronger reasoning only on Turn~1, right after faults/overrides/denials, and at stage transitions (\texttt{open}/\texttt{inspect}), dropping to a lighter tier on smooth continuation turns—defaulting to \texttt{low}$\to$\texttt{off}, with an optional heavier \texttt{high}$\to$\texttt{low} mode for multi-stage tasks. By default StreamRUA carries no multi-turn KV history (sending only current observations and receipts); enabling optional \emph{intra-episode KV history} (\texttt{+KV Hist.}, strictly single-episode with zero cross-episode memory) appends chronological turn pairs so the VLM reuses its prefix KV cache and remembers completed sub-goals. Experiments log episode-level \textbf{Time-to-First-Motion (TTFM)} (post-scan latency to first robot motion) and per-stage action latency breakdowns (Figure~\ref{fig:six_clocks}).

\subsection{Optional Non-Privileged Plugins and Cross-Simulator Adaptation}
\label{sec:grounding}

StreamRUA's runtime is decoupled from perception and low-level skills; all plugins read only calibrated images, proprioception, and task text (never simulator ground truth). We evaluate two optional plugins (ablated in \S\ref{sec:exp_ablations}): (1) a \textbf{3D vision plugin (\texttt{SAM3 + SoM})} that segments task objects, overlays Set-of-Mark IDs~\cite{yang2023som}, and estimates 3D centers/rim points from calibrated depth (falling back to direct \texttt{move}/\texttt{delta} visual servoing when disabled); and (2) a \textbf{frozen VLA skill plugin ($\pi_{0.5}$, Lane~B)} used only on \textsc{LIBERO} dual-lane articulated tasks. Keeping the core runtime unchanged, we extend Lane~A to \textsc{RoboSuite} 1.5 with three RGB-D geometric helpers (surface wiping, peg-in-hole alignment, and tabletop staging; details in Appendix~\ref{app:impl}), and to zero-depth \textbf{dual-arm pure-RGB \textsc{RoboDojo}} by initializing 3D tracks via \texttt{SAM3 + Depth-Anything-V2}, refining coordinates in place with head+wrist stereo triangulation before grasp descent, and pairing radial-tilt analytical IK with a three-stage closed-loop button press.

\section{Experiments}
\label{sec:exp}

\subsection{Protocol, Benchmarks, and Baselines}
\label{sec:exp_setup}

We evaluate StreamRUA with zero privileged simulator state and zero cross-episode memory across three physics simulators (\textsc{LIBERO}~\cite{liu2023libero}, \textsc{RoboSuite} 1.5~\cite{zhu2020robosuite}, and Isaac Sim 5.1 \textsc{RoboDojo}) and three robot morphologies (7D parallel-jaw \texttt{OSC\_POSE}, 6D gripperless \texttt{OSC\_POSE}, and 14-DoF bimanual ARX-X5 joint-space IK):
\begin{enumerate}
    \item \textbf{Full 4-Suite \textsc{LIBERO-PRO} (80 Tasks) \& Standard \textsc{LIBERO} (40 Tasks) (\S\ref{sec:exp_suites}):} All four official \textsc{LIBERO-PRO} suites (Spatial, Object, Goal, Long-10; each has 10 \texttt{Swap} spatial-swap tasks and 10 \texttt{Task} novel-instruction tasks, 80 total; official initial-state index \texttt{state=2}—where each \texttt{state} index selects a fixed official tabletop layout—\texttt{seed=7}, budgets 220/280/300/520) and standard \textsc{LIBERO} (40 tasks, \texttt{state=0}, while external reference rows ran on \texttt{state=1}), compared against standalone VLA and published RUA baselines evaluated as full systems in the same evaluation environment under the frozen \texttt{DeepSeek-V4.1-Flash-1214} backbone (each external system retains its own perception, prompt, and primitive harness; Tables~\ref{tab:pro80}--\ref{tab:std_robosuite}A).
    \item \textbf{Cross-Simulator \textsc{RoboSuite} 1.5 (25 Tasks) (\S\ref{sec:exp_suites}):} All five official CaP-Gym \textsc{RoboSuite} 1.5 tasks (\texttt{cube\_lifting}, \texttt{cube\_stack}, \texttt{cube\_restack}, \texttt{nut\_assembly}, and 6D gripperless \texttt{spill\_wipe} $\times$ seeds 0--4, Panda, \texttt{horizon=500}) running purely on Lane~A, compared against external RUA baselines under the same frozen \texttt{DeepSeek-V4.1-Flash-1214} backbone (Table~\ref{tab:std_robosuite}B).
    \item \textbf{Dual-Arm Pure-RGB \textsc{RoboDojo} (42 Tasks, \S\ref{sec:exp_suites}):} All 42 canonical 5-dimension tasks (Generalization 12, Memory 6, Precision 8, Long-Horizon 8, Open 8; \texttt{seed\_set=0}, 14-DoF ARX-X5 in Isaac Sim 5.1, zero depth sensors; reporting per-dimension SR and 0--100 partial-credit score along with their equal-weighted 5-dimension \emph{Macro} averages per official protocol) running purely on Lane~A with intra-episode KV history (evaluated on both \texttt{DeepSeek-V4.1-Flash-1214} and \texttt{Kimi-K3.1}), compared against the published external RUA baseline (Table~\ref{tab:robodojo}).
    \item \textbf{Dynamic Environments \& Live Responsiveness (\S\ref{sec:exp_dynamic}):} Three mid-execution disturbance scenarios on \textsc{LIBERO-PRO} Spatial-Swap—continuous smooth object drift ($\Delta = 2.9$\,cm over 20 steps), sudden large displacement ($\Delta = 8.7$\,cm), and live human instruction overrides—evaluated under \textbf{real-time 20\,Hz} simulation (physics advances continuously during VLM generation with $\ge 50$\,ms tick pacing; the disturbance harness triggers non-privileged SAM3 refreshes on fixed drift steps or impulse shifts).
    \item \textbf{Component Ablations \& Supplementary Checks (\S\ref{sec:exp_ablations}, Appendix~\ref{app:supp}):} Same-codebase ablations on the identical \texttt{OSC\_POSE} controller isolating streaming vs.\ \emph{blocking} execution (waiting for the full model reply before executing any action), thinking schedules (\texttt{off} / \texttt{low} / \texttt{adaptive}), and optional external plugins (SoM badges, SAM3, and $\pi_{0.5}$); SafetyGate stress checks and intra-episode KV history vs.\ thinking-tier breakdowns are provided in Appendix~\ref{app:supp}.
\end{enumerate}
Unless noted otherwise, StreamRUA uses \texttt{DeepSeek-V4.1-Flash-1214} over direct SSE, with explicit non-privileged plugin configurations per benchmark: \textsc{LIBERO-PRO} (Table~\ref{tab:pro80}) and Standard \textsc{LIBERO} dual-lane (Table~\ref{tab:std_robosuite}A) attach \texttt{SAM3+SoM} (RGB-D grounding) plus optional frozen $\pi_{0.5}$ (invoked only for articulated sub-tasks); Standard \textsc{LIBERO} Lane~A (Table~\ref{tab:std_robosuite}A) and \textsc{RoboSuite} 1.5 (Table~\ref{tab:std_robosuite}B) attach only \texttt{SAM3+SoM} (no $\pi_{0.5}$); and pure-RGB dual-arm \textsc{RoboDojo} (Table~\ref{tab:robodojo}) uses zero depth sensors and no $\pi_{0.5}$, attaching only pure-RGB vision plugins (\texttt{SAM3+SoM}, monocular \texttt{Depth-Anything-V2}, and head/wrist stereo triangulation).

\subsection{Official Multi-Benchmark Evaluation: LIBERO-PRO (80), Standard LIBERO (40), RoboSuite (25), and RoboDojo (42)}
\label{sec:exp_suites}

Tables~\ref{tab:pro80}--\ref{tab:robodojo} summarize full-system results across 187 canonical tasks in three simulators. Across benchmarks, StreamRUA achieves higher or comparable accuracy relative to external RUA baselines while cutting planner turns and wall-clock time substantially: it improves both success rate and speed on \textsc{LIBERO-PRO} (80 tasks, Table~\ref{tab:pro80}, 4.8$\times$--40.2$\times$ faster) and \textsc{RoboSuite} 1.5 (25 tasks, Table~\ref{tab:std_robosuite}B, 2.7$\times$--11.7$\times$ faster), and matches the accuracy range of external RUA baselines on Standard \textsc{LIBERO} (40 tasks, Table~\ref{tab:std_robosuite}A, where in-distribution $\pi_{0.5}$ leads as expected) and pure-RGB \textsc{RoboDojo} (42 tasks, Table~\ref{tab:robodojo}) at roughly an order-of-magnitude speedup (9.9$\times$--35.4$\times$ faster and 7.6$\times$--13.8$\times$ faster relative to the published reference time, respectively).

\begin{table}[t]
\centering
\caption{\textbf{Full-system 4-suite \textsc{LIBERO-PRO} comparison (80 tasks: Swap + Task, \texttt{state=2}).} All RUA systems share the frozen \texttt{DeepSeek-V4.1-Flash-1214} backbone in the same evaluation environment while retaining their respective perception/primitive harnesses, with each system's plugins and reasoning setting shown explicitly; standalone $\pi_{0.5}$ runs on our identical evaluator.}
\label{tab:pro80}
\resizebox{\linewidth}{!}{%
\begin{tabular}{llccccccccc}
\toprule
& & & \multicolumn{4}{c}{Per-Suite SR (\%)} & & & & \\
\cmidrule(lr){4-7}
Method & Perception / Plugins & Think & Spatial & Object & Goal & Long-10 & \textbf{PRO-80 SR (\%)} & Calls / Turns & Wall (s) & Wall Ratio \\
\midrule
$\pi_{0.5}$ (standalone VLA)~\cite{pi05_2025} & --- & --- & 50.0 & 5.0 & 15.0 & 0.0 & 17.5 (14/80) & --- & 28.2 & 1.1$\times$ \\
\texttt{CaP-X}~\cite{capx2026} & SimMask & \texttt{high} & 0.0 & 5.0 & 5.0 & 0.0 & 2.5 (2/80) & 2.5$^\ast$ & 124.1 & 4.8$\times$ \\
\texttt{uni-robot-agent}~\cite{yuan2026unirobot} & Depth+SAM3 & \texttt{high} & 30.0 & 40.0 & 30.0 & 20.0 & 30.0 (24/80) & 81.4$^\dagger$ & 379.6 & 14.8$\times$ \\
\texttt{CaPtain-Harness}~\cite{captain2026} & Depth+SAM3+Molmo2 & \texttt{on} (unset) & 60.0 & 80.0 & 35.0 & 15.0 & 47.5 (38/80) & 50.9 & 525.7 & 20.4$\times$ \\
\texttt{HexaShell}~\cite{fastrua2026} & SAM3+SimMask & \texttt{high} & 55.0 & 95.0 & 30.0 & 45.0 & 56.3 (45/80) & 40.4 & 438.8 & 17.1$\times$ \\
\texttt{Robo-Harness K1}~\cite{li2026k1} & Depth+LK & \texttt{high} & 55.0 & 90.0 & 50.0 & 35.0 & 57.5 (46/80) & 37.0 & 1034.7 & 40.2$\times$ \\
\texttt{Fast-RUA}~\cite{fastrua2026} & Depth+SAM3+SimMask & \texttt{high} & 60.0 & \textbf{100.0} & 30.0 & \textbf{50.0} & 60.0 (48/80) & 26.0 & 460.7 & 17.9$\times$ \\
\midrule
\rowcolor{ourrow}\textbf{StreamRUA (Ours)} & Depth+SAM3+$\pi_{0.5}$ & \texttt{low$\to$off} & \textbf{80.0} & 80.0 & \textbf{65.0} & 30.0 & \textbf{63.8} (51/80) & \textbf{4.36} & \textbf{25.7} & \textcolor{accentblue}{\textbf{1.0$\times$}} \\
\bottomrule
\end{tabular}}
\vspace{3pt}
\parbox{\linewidth}{\footnotesize Per-suite columns average 20 tasks each. Under \emph{Perception / Plugins}, \texttt{SimMask} denotes privileged simulator robot/object masks, \texttt{LK} denotes OpenCV optical-flow tracking, and \texttt{Molmo2} denotes \texttt{Molmo2-8B} point grounding; StreamRUA uses zero simulator masks and invokes $\pi_{0.5}$ only on articulated sub-tasks. The \emph{Think} column reports the reasoning setting: external baselines use their standard high-reasoning settings (\texttt{reasoning\_effort=high}; \texttt{CaPtain-Harness} passes only official \texttt{--enable-thinking on} without an explicit \texttt{reasoning\_effort}, deferring to the server default), whereas StreamRUA uses adaptive thinking (\texttt{low$\to$off}). $^\ast$\texttt{CaP-X} generates Python code blocks rather than primitive turns; this column reports the mean number of generated code blocks over the 63/80 episodes that ran without error (the remaining 17 episodes failed in official \texttt{\_extract\_code} when the reasoning model returned empty \texttt{content=None}; SR over those 63 non-error episodes is 3.2\%, 2/63). $^\dagger$\texttt{uni-robot-agent} counts raw API exchanges. \texttt{CaPtain-Harness} reports final success (38/80; 39/80 ever). \texttt{CaPtain-Harness} and \texttt{Fast-RUA} also report post-trained \texttt{Qwen} policies under separate protocols; here all RUA rows isolate zero-shot frozen \texttt{DeepSeek-V4.1-Flash-1214}, and StreamRUA is orthogonal to model post-training.}
\end{table}

\begin{table}[t]
\centering
\caption{\textbf{Standard \textsc{LIBERO} (40 tasks) and cross-simulator CaP-Gym \textsc{RoboSuite} 1.5 (25 tasks, seeds 0--4).} All external RUA baselines use the frozen \texttt{DeepSeek-V4.1-Flash-1214} backbone. Standard \textsc{LIBERO} external rows (\texttt{state=1}) are non-matched-state context relative to StreamRUA (\texttt{state=0}); bold in Panel~(A) marks the best RUA per column.}
\label{tab:std_robosuite}
\resizebox{\linewidth}{!}{%
\begin{tabular}{llccccccccc}
\toprule
\multicolumn{11}{l}{\textbf{(A) Standard \textsc{LIBERO} (40 Tasks: 10 per suite; \texttt{state=1} refs are non-matched-state context)}} \\
Method & Perception / Plugins & Think & Spatial & Object & Goal & Long-10 & & \textbf{Overall SR (\%)} & Turns & Wall (s) \\
\midrule
$\pi_{0.5}$ Standalone Ref.\ (\texttt{state=1})~\cite{pi05_2025} & --- & --- & 100.0 & 100.0 & 90.0 & 90.0 & & 95.0 (38/40) & --- & 60.6 \\
\texttt{HexaShell} Ref.\ (\texttt{state=1})~\cite{fastrua2026} & SAM3+SimMask & \texttt{high} & 70.0 & 80.0 & 60.0 & 10.0 & & 55.0 (22/40) & 39.2 & 959.5 \\
\texttt{Robo-Harness K1} Ref.\ (\texttt{state=1})~\cite{li2026k1} & Depth+LK & \texttt{high} & 60.0 & 80.0 & 50.0 & 50.0 & & 60.0 (24/40) & 38.8 & 900.9 \\
\texttt{Fast-RUA} Ref.\ (\texttt{state=1})~\cite{fastrua2026} & Depth+SAM3+SimMask & \texttt{high} & 50.0 & \textbf{100.0} & \textbf{80.0} & \textbf{60.0} & & \textbf{72.5} (29/40) & 26.4 & 269.3 \\
StreamRUA (No KV Hist., Dual-Lane, \texttt{state=0}) & Depth+SAM3+$\pi_{0.5}$ & \texttt{low$\to$off} & 80.0 & 80.0 & 70.0 & 20.0 & & 62.5 (25/40) & \textbf{4.60} & 29.9 \\
\rowcolor{ourrow}\textbf{StreamRUA (+KV History, Lane~A, \texttt{state=0})} & Depth+SAM3 & \texttt{high$\to$low} & \textbf{90.0} & 70.0 & \textbf{80.0} & 30.0 & & 67.5 (27/40) & 5.48 & \textbf{27.1} \\
\midrule
\multicolumn{11}{l}{\textbf{(B) Cross-Simulator CaP-Gym \textsc{RoboSuite} 1.5 (25 Tasks: 5 seeds/task; StreamRUA Lane~A only)}} \\
Method & Perception / Plugins & Think & Lift & Stack & Restack & Nut & Wipe & \textbf{Overall SR (\%)} & Turns & Wall (s) \\
\midrule
\texttt{CaP-X}$^\ast$~\cite{capx2026} & Depth+SAM3+3 tools$^\ast$ & \texttt{high} & 0.0 & 40.0 & 0.0 & 0.0 & \textbf{100.0} & 28.0 (7/25) & \textbf{2.04}$^\ast$ & 157.7 \\
\texttt{Robo-Harness K1}~\cite{li2026k1} & Depth+LK & \texttt{high} & \textbf{100.0} & \textbf{100.0} & 80.0 & 0.0 & 0.0 & 56.0 (14/25) & 38.0 & 685.2 \\
\rowcolor{ourrow}\textbf{StreamRUA (Ours)} & Depth+SAM3 & \texttt{low$\to$off}$^\ddagger$ & \textbf{100.0} & \textbf{100.0} & \textbf{100.0}$^\ddagger$ & \textbf{80.0} & 80.0 & \textbf{92.0} (23/25) & 3.52 & \textbf{58.4} \\
\bottomrule
\end{tabular}}
\vspace{3pt}
\parbox{\linewidth}{\footnotesize $^\ast$\texttt{CaP-X} runs official \texttt{multiturn\_vf} with live SAM3, Contact-GraspNet, PyRoKI, and Molmo2-8B (0/25 final sandbox errors; the Turns column reports mean generated Python code blocks per episode, and Wall reports mean per-trial wall-clock; 4/5 \texttt{cube\_lifting} trials reached intermediate completion before regenerating past horizon). $^\ddagger$\texttt{cube\_restack} runs with fixed \texttt{low} thinking (other four tasks use \texttt{adaptive: low$\to$off}; K1 uses its default single \texttt{high} configuration). StreamRUA mean TTFM is 1674.2\,ms (no KV history) / 2199.9\,ms (+KV History, Lane~A) on Standard \textsc{LIBERO} and 3570.1\,ms on \textsc{RoboSuite}.}
\end{table}

\begin{table}[t]
\centering
\caption{\textbf{Official full 42-task 5-dimension dual-arm pure-RGB \textsc{RoboDojo} benchmark} in Isaac Sim 5.1 (14-DoF ARX-X5, zero depth sensors, no privileged state; per-dimension SR\% / 0--100 native score).}
\label{tab:robodojo}
\small
\setlength{\tabcolsep}{4pt}
\resizebox{\linewidth}{!}{%
\begin{tabular}{lcccccccc}
\toprule
Method & Think & Gen.\ (12) & Mem.\ (6) & Prec.\ (8) & Long (8) & Open (8) & \textbf{Macro SR / Score} & Wall \\
\midrule
\texttt{uni-robot-agent} (DeepSeek)~\cite{yuan2026unirobot} & N/R & \textbf{16.7 / 20.4} & \textbf{36.1} / 38.3 & \textbf{6.3 / 16.3} & 4.2 / 14.8 & \textbf{43.8 / 45.8} & \textbf{21.39\% / 27.11} & 99.2\,min$^\ast$ \\
\rowcolor{ourrow}\textbf{StreamRUA} (\texttt{DeepSeek-V4.1-Flash-1214}, +KV Hist.) & \texttt{high} & \textbf{16.7} / 17.9 & 16.7 / 17.5 & 0.0 / 11.9 & \textbf{12.5 / 20.0} & 37.5 / 37.5 & 16.68\% / 20.96 & 13.1\,min \\
\rowcolor{ourrow}\textbf{StreamRUA} (\texttt{Kimi-K3.1}, +KV Hist.) & \texttt{high$\to$low} & \textbf{16.7} / 17.1 & 33.3 / \textbf{39.2} & 0.0 / 10.6 & \textbf{12.5 / 20.0} & 37.5 / 37.5 & 20.00\% / 24.87 & \textbf{7.2\,min} \\
\bottomrule
\end{tabular}}
\vspace{3pt}
\parbox{\linewidth}{\footnotesize $^\ast$Published reference from~\cite{yuan2026unirobot} (\texttt{DeepSeek-V4.1-Flash}, 42 tasks $\times$ 3 seeds $\times$ 2 layouts = 252 episodes, 3\,h/ep cap); reasoning effort is not reported (N/R) for DeepSeek in~\cite{yuan2026unirobot}, and 99.2\,min is the wall-clock time reported in its \S6.1 to reach a score of 25. StreamRUA evaluates 42 tasks $\times$ 1 layout (\texttt{seed\_set=0}, 0 runtime errors) and reports mean full-episode wall-clock time.}
\end{table}

\subsection{Dynamic Environments and Real-Time Responsiveness}
\label{sec:exp_dynamic}

Conventional simulation benchmarks pause physics while waiting for the VLM, hiding the timing mismatch between model inference and robot motion. Under real-time 20\,Hz simulation, Figure~\ref{fig:six_clocks} (and the single-request probe in Appendix Table~\ref{tab:sse_probe}) shows that Line~1 enters the controller within $<1$\,ms of arrival, whereas buffered Lines~2+ typically wait 2--3\,s (p90 $>4$\,s) behind earlier physical motions—making pre-execution validation essential.

\begin{figure}[t]
    \centering
    \includegraphics[width=0.92\textwidth]{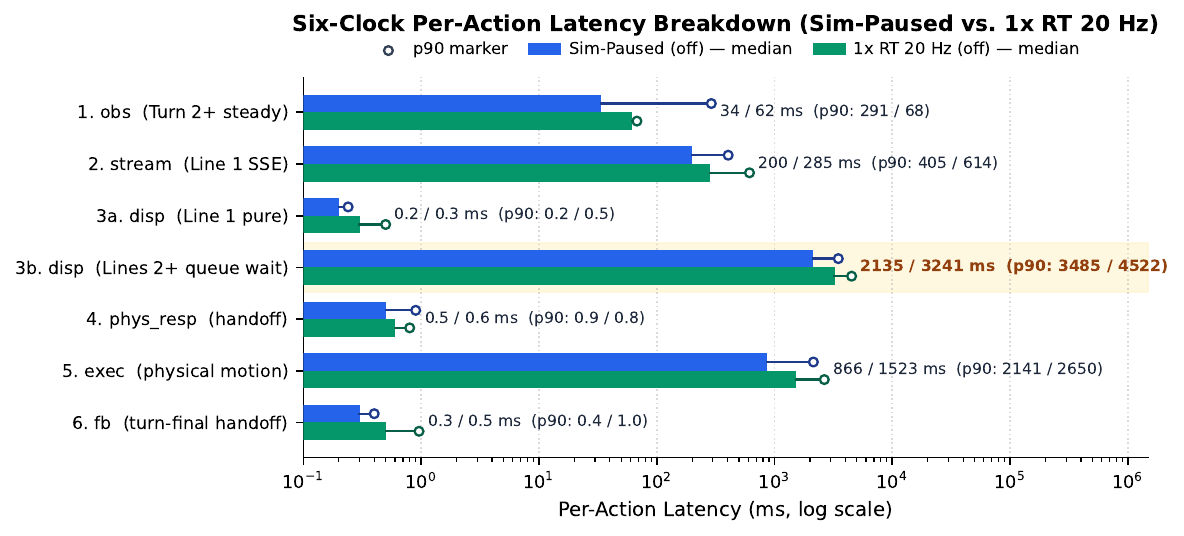}
    \caption{\textbf{Per-action latency breakdown} on \textsc{LIBERO-PRO} Spatial-Swap comparing paused (10 tasks \texttt{t0--t9}) vs.\ real-time 20\,Hz (5 tasks \texttt{t0, t2, t3, t5, t7}) runs (\texttt{DeepSeek-V4.1-Flash-1214}, \texttt{thinking=off}, median bars and p90 markers on a log scale). Line~1 reaches the controller in $0.2$--$0.3$\,ms, whereas queued Lines~2+ wait $2.1$--$3.2$\,s (p90 $3.5$--$4.5$\,s) for earlier motions to finish, explaining why pre-execution checks are needed.}
    \label{fig:six_clocks}
\end{figure}

Table~\ref{tab:dynamic} evaluates StreamRUA's local runtime mechanisms across three dynamic scenarios:
\begin{itemize}
    \item \textbf{Small Continuous Drift (Table~\ref{tab:dynamic}A, top):} Compared to flushing the queue on every scene update, StreamRUA corrects poses in place at matched success rate (50.0\%), eliminating all 22 queue flushes, halving planner turns ($6.6 \to 3.3$), and reducing total time.
    \item \textbf{Sudden Large Shift (Table~\ref{tab:dynamic}A, bottom):} Blindly executing stale coordinates fails every trial (0.0\%), whereas StreamRUA detects the large shift, aborts the outdated motion mid-flight, and replans immediately, restoring success to 60.0\%.
    \item \textbf{Live Human Override (Table~\ref{tab:dynamic}B):} Background monitoring cuts instruction acknowledgment from 6.75\,s to $<1$\,ms; paired with streaming dispatch, end-to-end override-to-action latency drops from 8.09\,s to 0.41\,s with thinking off (19.7$\times$ faster), or 1.26\,s with \texttt{low} thinking at higher accuracy (70.0\% vs.\ 60.0\%).
\end{itemize}

\begin{table}[t]
\centering
\caption{\textbf{Dynamic disturbances and live human overrides (\texttt{DeepSeek-V4.1-Flash-1214}, \textsc{LIBERO-PRO} Spatial-Swap, 256\,px).} (A) Small continuous drift and sudden large shift; (B) Mid-flight human instruction overrides under real-time 20\,Hz execution.}
\label{tab:dynamic}
\resizebox{\linewidth}{!}{%
\begin{tabular}{llcccccc}
\toprule
\multicolumn{8}{l}{\textbf{(A) Object Drift \& Sudden Large Shift}} \\
Scenario ($N$) & Method & SR (\%) & Wall (s) & Turns & In-Place Fixes & Queue Flushes & Mid-Flight Aborts \\
\midrule
\multirow{3}{*}{Drift 2.9\,cm, 20\,Hz ($N$=10)}
  & Flush Queue on Update (\texttt{low}) & \textbf{50.0} (5/10) & 31.94 & 6.60 & 0 & 22 & 0 \\
  & \cellcolor{ourrow}\textbf{StreamRUA (\texttt{low})} & \cellcolor{ourrow}\textbf{50.0} (5/10) & \cellcolor{ourrow}\textbf{26.61} & \cellcolor{ourrow}3.30 & \cellcolor{ourrow}\textbf{7} & \cellcolor{ourrow}\textbf{0} & \cellcolor{ourrow}0 \\
  & StreamRUA (\texttt{off}) & 30.0 (3/10) & 29.52 & \textbf{3.10} & \textbf{7} & \textbf{0} & 0 \\
\midrule
\multirow{2}{*}{Large Shift 8.7\,cm, Paused ($N$=5)}
  & Blind Execution (\texttt{off}) & 0.0 (0/5) & 17.38 & 7.20 & 0 & 0 & 0 \\
  & \cellcolor{ourrow}\textbf{StreamRUA (\texttt{off}, abort)} & \cellcolor{ourrow}\textbf{60.0} (3/5) & \cellcolor{ourrow}17.76 & \cellcolor{ourrow}\textbf{5.00} & \cellcolor{ourrow}1 & \cellcolor{ourrow}0 & \cellcolor{ourrow}\textbf{4} \\
\bottomrule
\end{tabular}}
\vspace{6pt}

\footnotesize
\setlength{\tabcolsep}{5pt}
\begin{tabular*}{\linewidth}{@{\extracolsep{\fill}}lccccc}
\toprule
\multicolumn{6}{l}{\textbf{(B) Live Human Instruction Override (Real-Time 20\,Hz, $N$=10)}} \\
Method & SR (\%) & Wall (s) & Turns & Ack (ms) & Override $\to$ Action (s) \\
\midrule
Blocking (\texttt{low}, no watchdog) & 60.0 (6/10) & 21.58 & 3.90 & 6754.8 & 8.09 \\
Blocking (\texttt{low}, with watchdog) & \textbf{70.0} (7/10) & 23.06 & 5.10 & \textbf{0.2} & 1.17 \\
\rowcolor{ourrow}\textbf{StreamRUA (\texttt{low})} & \textbf{70.0} (7/10) & 20.03 & 4.20 & 0.3 & 1.26 \\
\rowcolor{ourrow}\textbf{StreamRUA (\texttt{off})} & 60.0 (6/10) & \textbf{16.67} & \textbf{3.70} & 0.5 & \textbf{0.41} \\
\bottomrule
\end{tabular*}
\vspace{3pt}
\parbox{\linewidth}{\footnotesize In Panel~(A), $N=10$ covers all 10 \textsc{LIBERO-PRO} Spatial-Swap tasks (\texttt{t0--t9}) and $N=5$ covers the 5-task subset (\texttt{t0, t2, t3, t5, t7}) with a $(+7.5, -4.5)$\,cm impulse shift at step~4; event counts sum across $N$ episodes. In Panel~(B), all 10 tasks start with a decoy placement goal and are overridden mid-flight to the official task instruction (graded by the unmodified official evaluator); \emph{Ack} is acknowledgment latency and \emph{Override $\to$ Action} is end-to-end latency to the first corrected motion. Unperturbed 20\,Hz static pacing results appear in Appendix Table~\ref{tab:supp_safety_static}.}
\end{table}

\subsection{Component Ablations}
\label{sec:exp_ablations}

Table~\ref{tab:ablations} isolates StreamRUA's core runtime and plugin choices on the identical codebase and \texttt{OSC\_POSE} controller:
\begin{itemize}
    \item \textbf{Streaming \& Adaptive Thinking (Table~\ref{tab:ablations}A):} With thinking disabled (\texttt{off}), streaming runs 1.66$\times$ faster than blocking execution (9.42\,s vs.\ 15.65\,s) at identical accuracy. Fixed \texttt{low} thinking raises accuracy to 80.0\% at higher latency, whereas \emph{adaptive thinking} enables reasoning only on Turn~1, stage transitions, and faults—matching \texttt{low} accuracy (80.0\%) at near-\texttt{off} wall-clock time (9.73\,s).
    \item \textbf{Optional External Plugins (Table~\ref{tab:ablations}B):} Removing SAM3 collapses direct zero-shot 3D coordinate prediction (0\%); removing only visual SoM badges while keeping the text 3D table adds reasoning time (+55\%) or weakens \texttt{off} grounding. Disabling the optional $\pi_{0.5}$ skill lane affects only articulated \textsc{Goal} tasks (65.0\% $\to$ 50.0\%; \textsc{Spatial}/\textsc{Object} never call \texttt{skill}), while purely geometric StreamRUA still achieves 60.0\% on full PRO-80.
    \item \textbf{Supplementary Checks (Appendix~\ref{app:supp}):} Under a stress test that removes the prompt's descent reminder, SafetyGate intercepts 9 mid-air releases with zero drops (Appendix Table~\ref{tab:supp_safety_static}; plus 11 interceptions on main \textsc{Long-10}). Enabling intra-episode KV history helps multi-stage tasks and trims latency, while default \texttt{low}$\to$\texttt{off} remains most robust across tasks (Appendix Table~\ref{tab:kv_transfer}).
\end{itemize}

\begin{table}[t]
\centering
\caption{\textbf{Component ablations} on \textsc{LIBERO-PRO} subsets using the identical codebase and \texttt{OSC\_POSE} controller (\texttt{DeepSeek-V4.1-Flash-1214}).}
\label{tab:ablations}
\footnotesize
\setlength{\tabcolsep}{5pt}
\begin{tabular*}{\linewidth}{@{\extracolsep{\fill}}lccccc}
\toprule
\multicolumn{6}{l}{\textbf{(A) Streaming Dispatch \& Thinking Schedule (\textsc{LIBERO-PRO} Spatial-Swap, $N$=10)}} \\
Variant & Think & SR (\%) & TTFM (ms) & Wall (s) & Turns \\
\midrule
Blocking & \texttt{off} & 70.0 (7/10) & 295.3 & 15.65 & 3.10 \\
StreamRUA & \texttt{off} & 70.0 (7/10) & \textbf{290.9} & \textbf{9.42} & 3.00 \\
Blocking & \texttt{low} & \textbf{80.0} (8/10) & 1038.3 & 16.18 & 3.00 \\
StreamRUA & \texttt{low} & \textbf{80.0} (8/10) & 846.5 & 16.45 & 3.20 \\
\rowcolor{ourrow}\textbf{StreamRUA (adaptive)} & \texttt{low$\to$off} & \textbf{80.0} (8/10) & 1288.8 & 9.73 & \textbf{2.80} \\
\bottomrule
\end{tabular*}
\vspace{6pt}

\resizebox{\linewidth}{!}{%
\begin{tabular}{llcccc}
\toprule
\multicolumn{6}{l}{\textbf{(B) Optional External Plugins (Perception Plugins \& VLA Skill Lane)}} \\
Suite ($N$) & Variant & Think & SR (\%) & Wall (s) & Turns \\
\midrule
\multirow{4}{*}{\textsc{LIBERO-PRO} Spatial-Swap ($N$=10)}
  & \cellcolor{ourrow}\textbf{Full (+SAM3+SoM)} & \cellcolor{ourrow}\texttt{low$\to$off} & \cellcolor{ourrow}\textbf{80.0} (8/10) & \cellcolor{ourrow}\textbf{9.73} & \cellcolor{ourrow}\textbf{2.80} \\
  & w/o SoM badges & \texttt{low$\to$off} & \textbf{80.0} (8/10) & 15.06 & 2.90 \\
  & w/o SoM badges & \texttt{off} & 40.0 (4/10) & 15.48 & \textbf{2.80} \\
  & w/o SAM3 (\texttt{move}/\texttt{delta})$^\ast$ & \texttt{low$\to$off} & 0.0 (0/10) & 12.49 & 8.20 \\
\midrule
\multirow{2}{*}{\textsc{LIBERO-PRO} Goal+Long-10 ($N$=40)}
  & \cellcolor{ourrow}\textbf{Dual-Lane $+\pi_{0.5}$} & \cellcolor{ourrow}\texttt{low$\to$off} & \cellcolor{ourrow}\textbf{47.5} (Goal \textbf{65.0}, Long 30.0) & \cellcolor{ourrow}39.00 & \cellcolor{ourrow}\textbf{6.40} \\
  & Lane~A Only (w/o $\pi_{0.5}$) & \texttt{low$\to$off} & 40.0 (Goal 50.0, Long 30.0) & \textbf{37.53} & 9.50 \\
\bottomrule
\end{tabular}}
\vspace{3pt}
\parbox{\linewidth}{\footnotesize $^\ast$Includes 6/10 runtime/parser errors. On \textsc{Goal+Long-10}, SafetyGate intercepted 11 (all on \textsc{Long-10}) and 17 mid-air releases respectively; \textsc{Spatial} and \textsc{Object} called \texttt{skill} 0/40 times.}
\end{table}

\FloatBarrier
\section{Limitations and Conclusion}
\label{sec:limitations}

\paragraph{Limitations.}
First, StreamRUA is primarily an engineering and systems contribution: individual mechanisms such as line streaming, rule-based pose re-binding, proprioceptive checks, release heuristics, and optional perception/VLA plugins draw on established ideas rather than introducing a new learned policy or perception model, so overall capability remains bounded by the underlying VLM, optional plugins, and handcrafted geometric/safety rules. Second, all evaluations run in simulation (\textsc{LIBERO}, \textsc{RoboSuite} 1.5, and Isaac Sim 5.1 \textsc{RoboDojo}) rather than on physical hardware, where camera calibration drift, network jitter, and real contact dynamics add unmodeled noise. Dynamic regimes ($N=5\text{--}10$) and \textsc{RoboSuite} (5 seeds/task) use modest sample sizes, Standard \textsc{LIBERO} external references use \texttt{state=1} rather than \texttt{state=0}, and tight-tolerance pure-RGB \textsc{RoboDojo} Precision tasks remain challenging without depth sensors (0\% full SR, 10.6--11.9 partial score). In the current runtime, SAM3 scans run synchronously on event/periodic triggers (with Turn-1 initial scan latency reported in the \texttt{obs} stage of Figure~\ref{fig:six_clocks} rather than post-scan TTFM) and wall-clock 20\,Hz real-time pacing uses synchronous $\le 50$\,ms sleeps; moving perception to an asynchronous tracker thread and eliminating loop sleeps are direct next steps. Finally, the DSL release guard checks end-effector clearance rather than held-object bottom geometry and does not gate internal gripper motions inside frozen $\pi_{0.5}$ chunks, whose OOD generalization still limits \textsc{LIBERO-PRO} \textsc{Long-10} to 30.0\%.

\paragraph{Conclusion.}
We presented \textbf{StreamRUA}, a training-free, full-duplex streaming runtime over standard robot controllers that requires no privileged simulator state, extra verifier models, or policy retraining. By streaming self-contained single-line action primitives and validating each queued command locally right before execution—correcting small 3D drifts in place, immediately aborting the active stream and clearing stale commands upon proprioceptive faults, large shifts, or live human overrides, and checking support clearance before gripper release—together with structured execution receipts, adaptive thinking, and optional intra-episode history, StreamRUA combines multi-step call efficiency with responsive closed-loop control. Across 187 zero-shot tasks in three simulators, it achieves higher or comparable accuracy at substantially lower wall-clock time, eliminates drift-induced queue flushes under real-time 20\,Hz execution, and cuts live human-override latency by over an order of magnitude. Code, logs, and evaluation harnesses are released at \url{https://github.com/synsis/StreamRUA}.

\bibliographystyle{\BibStyle}
\bibliography{references}

\appendix
\section{Implementation Details: Default Parameters and Geometric Primitives}
\label{app:impl}

\paragraph{Default Runtime, Safety, and Plugin Hyperparameters.}
Table~\ref{tab:hyperparams} lists all concrete default parameter values used in our experiments. In our current Python runtime, the unified streaming provider supports both OpenAI-compatible Chat Completions and \texttt{/v1/responses} SSE endpoints, reading chunks on a dedicated background HTTP thread (terminated immediately via \texttt{Provider.aclose()} on early preemption) while the cooperative asyncio loop yields after every control tick (\texttt{await asyncio.sleep(0)}); event-triggered perception scans and $\le 50$\,ms pacing sleeps in \texttt{--realtime-1x} briefly block the loop while SSE chunks continue buffering. Optional VLM risk checks (\texttt{enable\_vlm\_risk=False}) and fast ROI deciders (disabled placeholder \texttt{LocalDecider}) are disabled in all main evaluations, and KV episodic history (\texttt{--enable-history}) is off by default; \textsc{LIBERO} dual-lane runs connect to a local \texttt{openpi} $\pi_{0.5}$ server.

\begin{table}[h]
\centering
\caption{\textbf{Default runtime, safety, and plugin hyperparameters} used in our experiments.}
\label{tab:hyperparams}
\resizebox{\linewidth}{!}{%
\begin{tabular}{lll}
\toprule
Subsystem & Parameter & Default Value \\
\midrule
Streaming \& Context & Line budget $K$; max consecutive \texttt{inspect}s; receipt / feedback window & $K=6$; max $2$; last $10$ / last $6$ \\
Control \& Pacing & Control rate $f_{\text{ctrl}}$; monitor poll interval; static RGB subsampling & $20$\,Hz; $50$\,ms; ticks $0$, $4k$, terminal \\
Pre-Execution Checks & Age cap $t_{\max}$; drift tolerances (grasp / place / approach / follow); version jump $\delta_{\text{ver}}$ & $120$\,s; $3.5 / 5.5 / 6.0 / 6.0$\,cm; $6.0$\,cm \\
Grasp Offset & Holding width threshold; offset damping \& clip & $4.5$\,mm; $0.85$, $\pm 8.0$\,cm \\
Proprioceptive Faults & Empty grasp width; slip width (consecutive ticks); stall step (distance, ticks) & $<3.2$\,mm; $<2.8$\,mm ($3$ ticks); $<0.5$\,mm/tick ($>2.5$\,cm, $10$ ticks) \\
SafetyGate & Workspace $\mathcal{W}$; max $|\Delta|$ / lift; release ceiling $(h_{\max}, r_{\max})$ & $x,y\in[-0.65,0.65]$\,m, $z\in[-0.05,1.55]$\,m; $0.35$\,m / $[-0.25,0.35]$\,m; $8.5 / 14.0$\,cm \\
Adaptive Thinking & Default schedule; output token cap (base $\to$ elevated) & \texttt{low}$\to$\texttt{off}; $512 \to 2048$ \\
SAM3 Plugin & Same-label / cross-label assoc.\ (score margin); dedup; drift refresh period & $14.0$\,cm / $4.5$\,cm lat., $<3.2$\,cm vert.\ ($>0.05$); $4.5 / 3.2$\,cm; every $5$ drift steps \\
VLA Skill Plugin & Chunk size $H_{\text{vla}}$; per-skill step bounds (default) & $5$ steps; $[10, 180]$ (def.\ $60$); disabled on \textsc{RoboSuite}/\textsc{RoboDojo} \\
Pure-RGB \textsc{RoboDojo} & Mono-to-stereo calibration bounds (initial / post-release); analytical LM-IK seeds & $(8.0, 10.0)$\,cm / $(5.5, 6.0)$\,cm; $9$ seeds \\
\bottomrule
\end{tabular}}
\end{table}

\begin{table}[h]
\centering
\caption{\textbf{Single-probe multimodal SSE streaming profile} on a real 256$\times$256 \textsc{LIBERO} frame + 3D Scene Table ($N=1$ request per mode; all latencies in ms). \emph{Line-1 \texttt{stream}} is total request-to-newline latency (\texttt{net}+\texttt{inf}+\texttt{line}).}
\label{tab:sse_probe}
\resizebox{\linewidth}{!}{%
\begin{tabular}{llrrrrrc}
\toprule
Model & Mode & \texttt{net} (ms) & First Content (ms) & \textbf{Line-1 \texttt{stream} (ms)} & Full Reply (ms) & Reason Chars & Valid DSL \\
\midrule
\texttt{DeepSeek-V4.1-Flash-1214} & \texttt{thinking=off} & 103.7 & 103.8 & \textbf{121.9} & \textbf{285.0} & 0 & 7/7 \\
\texttt{DeepSeek-V4.1-Flash-1214} & \texttt{reasoning=low} & 79.8 & 1730.6 & 1771.6 & 1858.0 & 673 & 7/7 \\
\texttt{DeepSeek-V4.1-Flash-1214} & \texttt{reasoning=high} & 82.2 & 1281.9 & 1303.2 & 1453.2 & 1004 & 7/7 \\
\texttt{GLM-5.3-Flash} (optional fast model) & \texttt{low} & 91.2 & 92.4 & \textbf{135.7} & 394.9 & 0 & 7/7 \\
\bottomrule
\end{tabular}}
\end{table}

\paragraph{Affordance-to-Waypoint Mapping and \texttt{OSC\_POSE} Tracking.}
With $\Delta z = z_{\text{top}} - z_{\min}$ from the 95th and 5th height percentiles of backprojected mask points $\mathcal{P}$, symbolic affordances map deterministically to $(\mathbf{p}^*, \psi^*)$:
\begin{itemize}
    \item \textbf{Pregrasp \& Grasp:} Whole-word matched hollow-vessel labels (\texttt{bowl}, \texttt{mug}, \texttt{cup}, \texttt{ramekin}, \texttt{basket}, \texttt{caddy}, \texttt{plate}, excluding closed pots such as \texttt{moka}) target the 95th-percentile top-band rim point $\mathbf{r}$ with radial jaw yaw $\psi_{\text{radial}} = \operatorname{atan2}(-(r_x - c_x),\, r_y - c_y)$ wrapped modulo $180^\circ$ to $[-90^\circ, 90^\circ]$ whenever $\|(r_x - c_x, r_y - c_y)\|_2 > 1.5$\,cm; solid objects target $\mathbf{c}$. Approach height is $z_{\text{pregrasp}} = \max(z_{\text{top}} + 0.09,\, c_z + 0.11)$\,m; continuous depth ramps respect Panda finger-to-palm clearance via $z_{\text{grasp}} = z_{\text{top}} - \operatorname{clip}(0.65\,\Delta z,\, 0.010,\, 0.034)$\,m (hollow) and $z_{\text{top}} - \operatorname{clip}(0.35\,\Delta z,\, 0.015,\, 0.028)$\,m (solid), while \texttt{handle} targets $\mathbf{c}$.
    \item \textbf{Placement \& Transit Envelope:} Placement heights are $z_{\text{preplace}} = z_{\text{top}} + 0.15$\,m and $z_{\text{support}} = z_{\text{top}} + 0.025$\,m for open receptacles (\texttt{basket}/\texttt{caddy}/\texttt{bin}) or $z_{\text{top}} + 0.045$\,m otherwise. Loaded \texttt{preplace} rises vertically to $z_{\text{transit}} = \min(1.28, \max(z_{\text{start}}, z_{\text{goal}} + 0.09))$\,m on \textsc{LIBERO} (capped at $1.30$\,m on \textsc{RoboSuite}), translates horizontally until within $4.5$\,cm laterally, and then descends.
    \item \textbf{Proportional Controller \& Contact Settling:} Each primitive tracks $(\mathbf{p}^*, \psi^*)$ with clipped proportional velocity $\mathbf{v} = \operatorname{clip}(18(\mathbf{p}^* - \mathbf{p}_{\text{eef}}),\, \pm v_{\max})$ ($v_{\max} = 0.55$ \texttt{slow}, $0.80$ \texttt{normal}) and minimum-angle $180^\circ$-symmetric top-down orientation control, terminating at $\|\mathbf{p}^* - \mathbf{p}_{\text{eef}}\|_2 < \epsilon_p$ ($8$\,mm \texttt{slow}, $14$\,mm \texttt{normal}) and rotation error $< 8^\circ$ within step caps of 64 (\texttt{pregrasp}/\texttt{preplace}), 48 (\texttt{slow}), and 36 (\texttt{normal}) on \textsc{LIBERO} (distance-scaled up to 120 on \textsc{RoboSuite}). During \texttt{support} descent, 4 consecutive low-motion ticks ($<0.8$\,mm/tick) within $4.5$\,cm laterally and $z_{\text{eef}} - z_{\text{goal}} \in [-2.5, 3.2]$\,cm register gentle contact settling strictly below the $8.5$\,cm release floor.
\end{itemize}

\paragraph{Cross-Simulator Non-Privileged RGB-D Primitives (\textsc{RoboSuite} 1.5, Lane~A Only).}
Three morphology-/viewpoint-keyed RGB-D primitives extend Lane~A without privileged simulator state:
\begin{enumerate}
    \item \emph{Gripperless Surface Sweep (\texttt{dof}=0; \texttt{spill\_wipe}):} For flat patches ($\Delta z \le 3.5$\,cm, span $\ge 4$\,cm), an SVD plane fit ($|n_z| \ge 0.96$) estimates $z_{\text{plane}}$; \texttt{reach ... support} executes a step-interruptible, resumable boustrophedon multi-lane sweep (lane spacing $\le 5.8$\,cm, press depth $z_{\text{plane}} - 2.2$\,cm, all waypoints pre-validated against workspace bounds).
    \item \emph{Aperture-to-Post Alignment \& Compliant Insertion (near-overhead $|T_{\text{world}\leftarrow\text{cam}}[2,2]| \ge 0.85$; \texttt{nut\_assembly}):} Connected-component hole filling (\texttt{binary\_fill\_holes}) extracts interior depth recesses ($\ge 1.0$\,cm below $z_{\text{top}}$), projects hole pixels along camera rays onto $z = z_{\text{top}}$ to remove parallax, fits minimum-area 2D OBB angles on $[0^\circ, 90^\circ)$ for the aperture and slender vertical posts ($\Delta z \ge 6$\,cm, aspect $\ge 1.5$), and localizes the asymmetric protruding handle. After \texttt{close}, a rigid \texttt{HeldApertureState} stores grasp-to-aperture vector $\mathbf{v}_{\text{grasp}}$, signed yaw $\psi_{\text{grasp}}$, and aperture angle $\theta_{\text{ap}}$; placement picks the reach-optimal $90^\circ$-symmetric yaw offset $\Delta\psi$ minimizing $\|\mathbf{p}_{\text{eef,xy}}(\Delta\psi)\|_2 + 5{\times}10^{-4}|\Delta\psi|$, where $\mathbf{p}_{\text{eef,xy}}(\Delta\psi) = \mathbf{c}_{\text{post,xy}} - R(\Delta\psi)\mathbf{v}_{\text{grasp}}$ (without $180^\circ$ jaw flips), and runs a 17-point fine-first lateral micro-search ($5/10/16$\,mm) upon sustained Z-stall above the post shaft.
    \item \emph{Tabletop Staging Patch \& Post-Release Rescan (stacked solid pair; \texttt{cube\_restack}):} When two unattached non-aperture, non-post solid objects are vertically stacked (lateral separation $\le 5.5$\,cm, $\Delta z_{\text{top}} \ge 2.0$\,cm), StreamRUA validates a clear $\pm 3.5$\,cm tabletop footprint on the depth map ($\ge 84\%$ inliers within $\pm 1.4$\,cm of $z_{\text{table}}$, $\ge 6.0$\,cm clearance from physical footprints) and registers one \texttt{rgbd\_support\_patch} (\texttt{preplace}/\texttt{support} only, isolated from physical-object association, rejected by admission for \texttt{pregrasp}/\texttt{grasp}/\texttt{close}, and retired once occupied), paired with a bounded post-clearance SAM3+RGB-D rescan of retired released labels after an open-gripper lift.
\end{enumerate}

\section{Supplementary Ablations}
\label{app:supp}

This appendix provides two supplementary checks referenced in Sections~\ref{sec:exp_dynamic}--\ref{sec:exp_ablations}: (1) SafetyGate release-guard stress tests and unperturbed 20\,Hz static pacing (Table~\ref{tab:supp_safety_static}), and (2) intra-episode KV history $\times$ Turn-2+ thinking breakdowns (Table~\ref{tab:kv_transfer}).

\begin{table}[h]
\centering
\caption{\textbf{SafetyGate release-guard checks and unperturbed 20\,Hz static pacing} (\texttt{DeepSeek-V4.1-Flash-1214}, \textsc{LIBERO-PRO} Spatial-Swap; $N=10$ covers all 10 tasks \texttt{t0--t9} and $N=5$ covers subset \texttt{t0, t2, t3, t5, t7}). In standard prompted \texttt{adaptive} runs, SafetyGate fires 0 times (80\% vs.\ 60\% reflects run-to-run variance); removing the prompt's descent reminder under \texttt{off} directly exercises the guard, intercepting 9 mid-air releases (zero drops above 8.5\,cm).}
\label{tab:supp_safety_static}
\resizebox{\linewidth}{!}{%
\begin{tabular}{llccccc}
\toprule
Check ($N$) & Configuration & SR (\%) & TTFM (ms) & Wall (s) & Turns & Safety Denials \\
\midrule
\multirow{2}{*}{Standard SafetyGate ($N$=10)}
  & \cellcolor{ourrow}\textbf{Full (\texttt{low$\to$off}, guard ON)} & \cellcolor{ourrow}\textbf{80.0} (8/10) & \cellcolor{ourrow}1288.8 & \cellcolor{ourrow}\textbf{9.73} & \cellcolor{ourrow}\textbf{2.80} & \cellcolor{ourrow}0 \\
  & Guard OFF (\texttt{low$\to$off}) & 60.0 (6/10) & 1235.4 & 16.45 & 3.50 & 0 \\
\midrule
\multirow{2}{*}{No-Descent-Hint Stress ($N$=10)}
  & Guard OFF (\texttt{off}) & 60.0 (6/10) & 286.6 & 14.80 & 3.50 & 0 \\
  & Guard ON (\texttt{off}) & 50.0 (5/10) & 297.8 & 17.10 & 4.70 & \textbf{9} \\
\midrule
\multirow{2}{*}{Static 20\,Hz Pacing ($N$=5)}
  & Blocking (\texttt{low}) & \textbf{100.0} (5/5) & 793.2 & 12.44 & 2.00 & 0 \\
  & \cellcolor{ourrow}\textbf{StreamRUA (\texttt{off})} & \cellcolor{ourrow}\textbf{100.0} (5/5) & \cellcolor{ourrow}\textbf{372.7} & \cellcolor{ourrow}\textbf{11.27} & \cellcolor{ourrow}2.00 & \cellcolor{ourrow}0 \\
\bottomrule
\end{tabular}}
\end{table}

\begin{table}[h]
\centering
\caption{\textbf{Multi-turn KV episodic history $\times$ Turn-2+ thinking breakdown} (Pure Lane~A, \texttt{DeepSeek-V4.1-Flash-1214}). KV history helps multi-stage tasks and trims latency, whereas forcing \texttt{high$\to$low} degrades \texttt{nut\_assembly} (inducing manual \texttt{move} offsets on Turn~2+), justifying default \texttt{low$\to$off}.}
\label{tab:kv_transfer}
\resizebox{\linewidth}{!}{%
\begin{tabular}{llcccc}
\toprule
Task ($N$) & Configuration & SR (\%) & TTFM (ms) & Wall (s) & Turns \\
\midrule
\multirow{3}{*}{Std.\ \textsc{LIBERO} Long-10 (\texttt{state=0}, $N$=10)}
  & No KV History (\texttt{low$\to$off}) & 10.0 (1/10) & \textbf{1137.4} & 71.01 & 13.20 \\
  & +KV History (\texttt{low$\to$off}) & 20.0 (2/10) & 1222.4 & \textbf{42.80} & \textbf{10.60} \\
  & \cellcolor{ourrow}\textbf{+KV History (\texttt{high$\to$low})} & \cellcolor{ourrow}\textbf{30.0} (3/10) & \cellcolor{ourrow}1944.6 & \cellcolor{ourrow}53.82 & \cellcolor{ourrow}11.10 \\
\midrule
\textsc{RoboSuite} \texttt{cube\_restack} (seeds 0--4, $N$=5)
  & \cellcolor{ourrow}\textbf{+KV History (\texttt{high$\to$low})} & \cellcolor{ourrow}\textbf{100.0} (5/5) & \cellcolor{ourrow}2684.1 & \cellcolor{ourrow}\textbf{68.55} & \cellcolor{ourrow}\textbf{5.20} \\
\midrule
\multirow{2}{*}{\textsc{RoboSuite} \texttt{nut\_assembly} (seeds 0--4, $N$=5)}
  & \cellcolor{ourrow}\textbf{+KV History (\texttt{low$\to$off})} & \cellcolor{ourrow}\textbf{80.0} (4/5) & \cellcolor{ourrow}\textbf{2772.6} & \cellcolor{ourrow}\textbf{58.44} & \cellcolor{ourrow}\textbf{4.60} \\
  & +KV History (\texttt{high$\to$low}) & 20.0 (1/5) & 3210.9 & 117.44 & 7.40 \\
\bottomrule
\end{tabular}}
\vspace{3pt}
\parbox{\linewidth}{\footnotesize SafetyGate denials on \textsc{LIBERO-10}: 4 / 12 / 11; 0 on \textsc{RoboSuite}.}
\end{table}

\end{document}